\documentclass[letterpaper]{article} % DO NOT CHANGE THIS
\usepackage{aaai2027}  % DO NOT CHANGE THIS
\usepackage[hyphens]{url}  % DO NOT CHANGE THIS
\usepackage{graphicx} % DO NOT CHANGE THIS
\usepackage{natbib}  % DO NOT CHANGE THIS AND DO NOT ADD ANY OPTIONS TO IT
\usepackage{caption} % DO NOT CHANGE THIS AND DO NOT ADD ANY OPTIONS TO IT
\usepackage{algorithm}
\usepackage{algorithmic}
\usepackage{amsmath} 
\usepackage{amssymb}
\usepackage{multirow} 
\usepackage[table]{xcolor}
\newcommand{\ie}{{\em i.e.,~}}      % i.e.
\definecolor{groupgray}{gray}{0.94}
\definecolor{oursblue}{RGB}{226,240,255}

\usepackage{newfloat}
\usepackage{listings}
\DeclareCaptionStyle{ruled}{labelfont=normalfont,labelsep=colon,strut=off} % DO NOT CHANGE THIS
\floatstyle{ruled}
\newfloat{listing}{tb}{lst}{}
\floatname{listing}{Listing}

\usepackage{booktabs}

\title{TTT-360: Geometry-Guided Test-Time Training for Zero-Shot \\ Panoramic Depth Estimation}
\author{Jiayi Yuan, De Wen Soh, Na Zhao\corresponding}
\affiliations{
    Singapore University of Technology and Design\\
    jiayi\_yuan@mymail.sutd.edu.sg, dewen\_soh@sutd.edu.sg, na\_zhao@sutd.edu.sg
}

\begin{document}

\maketitle

\begin{abstract}
Panoramic depth estimation is essential for 360° spatial perception, but its progress is constrained by the scarcity of large-scale panoramic depth annotations. A promising alternative is to exploit the strong geometric priors of perspective depth foundation models by projecting a panorama into perspective views, estimating their depths, and fusing them back into the panoramic domain. However, panorama-derived views deviate from the perspective training distribution in field of view, camera configuration, and spherical sampling, often causing cross-view misalignment after fusion.
In this work, we revisit divide-then-fuse panoramic depth estimation through the lens of test-time training and propose \textbf{TTT-360}, a zero-shot framework that adapts pretrained depth models to each test panorama. Our key insight is that overlapping regions between perspective views are more than fusion boundaries; they expose cross-view discrepancies that can be transformed into self-supervised test-time geometric cues through consistency enforcement. To make this supervision reliable, we introduce gradient consensus-guided reliability routing, which identifies reliable views from their prediction-space gradient agreement and uses them as stop-gradient anchors for asymmetric cross-view supervision. For efficient adaptation, TTT-360 updates only lightweight norm-preserving directional adapters in attention layers, refining geometry-sensitive context aggregation while retaining pretrained depth priors. Extensive experiments on indoor and outdoor benchmarks show that TTT-360 consistently improves diverse depth backbones and produces more accurate, geometrically consistent panoramic depth.
\end{abstract}

\section{Introduction}
Panoramic depth estimation aims to recover dense 3D geometry from omnidirectional images, enabling 360° spatial perception for virtual reality~\cite{huang20176, zhang2023survey}, embodied AI~\cite{winters2000omni, briggs2006robot}, and large-scale 3D reconstruction~\cite{sun2021indoor, jiang2023se}. 
Despite its importance, panoramic depth estimation remains fundamentally limited by data scarcity: collecting large-scale, accurate panoramic depth annotations is costly, labor-intensive, and complicated by spherical imaging geometry~\cite{zioulis2018omnidepth,cruz2021zillow}. 
In contrast, recent perspective depth foundation models, such as UniDepth~\cite{piccinelli2024unidepth} and DepthAnything~\cite{lin2025depth}, have learned strong metric geometric priors from massive perspective data and show impressive generalization. 
A natural question therefore arises: can these perspective depth priors be effectively reused for zero-shot panoramic depth estimation without panoramic supervision?

Existing zero-shot approaches mainly follow two directions.
Data-driven approaches adapt depth foundation models to the panoramic domain through panoramic data construction, pseudo-label generation, or panorama-specific supervision~\cite{wang2024depth, li20252, jiang2025depth, cao2025panda, lin2025depthDAP}. 
While effective, these methods remain data-dependent and require costly panoramic-domain adaptation. 
Divide-then-fuse approaches~\cite{rey2022360monodepth, peng2023high, jung2025rpg360} avoid such training by decomposing an equirectangular panorama into perspective views, predicting their depths with off-the-shelf perspective depth foundation models, and fusing them back into the panoramic domain.
This strategy allows the foundation model to operate under its native perspective input format. 
However, panorama-derived perspective views differ from standard perspective training data in field of view, camera-pose configuration, and overlap distribution. 
As a result, their predictions often exhibit cross-view depth inconsistency and geometric misalignment after spherical reprojection. 
Existing divide-then-fuse methods typically handle such inconsistency by post-hoc registration~\cite{peng2023high}, blending~\cite{rey2022360monodepth}, or graph optimization~\cite{jung2025rpg360}, treating it as a fusion artifact rather than correcting the underlying panoramic-domain mismatch.

In this paper, we revisit divide-then-fuse panoramic depth estimation through the lens of test-time training (TTT)~\cite{sun2020test, gandelsman2022test, niu2022efficient}. 
Our key observation is that the overlapping regions %exposing
that expose cross-view inconsistencies also provide %the 
a natural self-supervised signal for correcting them: views projected from the same panorama should agree on their shared 3D geometry after spherical reprojection.  
Based on this perspective, we propose \textbf{TTT-360}, a zero-shot TTT framework that adapts perspective depth foundation models to each test panorama by enforcing geometric consistency among overlapping perspective predictions.  
This converts divide-then-fuse from a fixed inference pipeline into a cross-view consistency-driven adaptation problem. This reformulation raises two key questions: 
\textbf{(i)} \textit{how can we construct a reliable consistency objective from imperfect overlapping predictions}, and 
\textbf{(ii)} %where
\textit{how should the model be updated to adapt efficiently without overwriting its pretrained depth prior}? 

For question \textbf{(i)}, naive symmetric consistency is insufficient, as unreliable views caused by distortion, textureless regions, distant structures, or noisy correspondences may propagate erroneous updates to more stable predictions. 
We therefore introduce a \textit{gradient consensus-guided reliability routing objective}. 
Each view-level consistency loss induces a prediction-space correction direction that reflects how the view would update the current depth predictions. 
Views whose correction directions align with the dominant direction supported across views are considered more reliable and selected as stable stop-gradient anchors, while conflicting views are optimized toward them. 
This converts symmetric consistency into asymmetric, reliability-aware geometric propagation and reduces destructive test-time updates.

For question \textbf{(ii)}, naively fine-tuning the entire depth foundation model at test time is both inefficient and risky, as it may overwrite the pretrained monocular depth prior. 
The mismatch we aim to correct is not a lack of depth prediction capability, but an error in how geometric context is aggregated under panoramic view configurations. 
Since attention modules are widely used in modern depth foundation models and play a central role in context aggregation, we propose an \textit{attention-only adaptation strategy}.
Specifically, we keep the pretrained backbone frozen and inject lightweight directional adapters into the query-key-value and output projection matrices of selected attention layers. 
Rather than freely updating projection weights, our directional parameterization preserves the pretrained response scale of attention projections while adapting their feature transformation to panoramic geometry, enabling geometry-sensitive refinement without destabilizing the depth prior.

To summarize, our main contributions are as follows: 
\begin{itemize}
    \item We propose TTT-360, a zero-shot test-time training framework that reformulates divide-then-fuse panoramic depth estimation as cross-view consistency-driven self-supervised adaptation, requiring no panoramic depth labels or original perspective training data. 
    \item We introduce a gradient consensus-guided asymmetric consistency loss as the test-time adaptation objective that dynamically identifies reliable views via gradient consensus and routes them as stop-gradient anchors for robust asymmetric cross-view supervision. 
    \item We introduce lightweight directional adapters into attention projections of perspective foundation models, enabling efficient attention-only test-time fine-tuning that refines geometry-sensitive context aggregation while preserving the frozen backbone's pretrained depth priors.
    \item Our model-agnostic, plug-and-play framework consistently improves diverse depth backbones across panoramic benchmarks. It reduces AbsRel by 12\% relative to the previous state of the art on Stanford2D3D~\cite{armeni2017joint} with only 1.1M trainable parameters.
\end{itemize}

\section{Related Works}
\noindent\textbf{In-domain Panoramic Depth Estimation.}
Existing methods are typically trained directly in the panoramic domain to predict dense depth from equirectangular panoramas (\ie ERP images). They can be broadly categorized into sphere-aware and projection-based approaches. Sphere-aware methods employ spherical convolutions~\cite{zioulis2018omnidepth}, distortion-aware operators~\cite{tateno2018distortion}, panoramic transformers~\cite{sun2021hohonet,shen2022panoformer}, or geometry-aware attention~\cite{zhuang2023spdet} to model spherical geometry. Projection-based methods~\cite{wang2020bifuse,jiang2021unifuse,li2022omnifusion,ai2024elite360d} alleviate ERP distortion by decomposing panoramas into perspective representations and fusing their predictions. However, both paradigms typically rely on panorama-specific supervision and tailored architectures, limiting scalability and generalization.

\noindent\textbf{Zero-shot Panoramic Depth Estimation.}
The strong generalization of depth foundation models, such as UniDepth~\cite{piccinelli2024unidepth} and DepthAnything~\cite{yang2024depth2,lin2025depth}, has motivated their use for zero-shot panoramic depth estimation. Existing methods mainly follow two paradigms: data-driven adaptation and divide-then-fuse inference.
Data-driven methods build panorama-aware depth models using synthetic panoramic RGB-depth pairs~\cite{li20252}, pseudo-label distillation from perspective foundation models~\cite{wang2024depth,cao2025panda}, or panorama-specific architectures~\cite{jiang2025depth,li20252}, but require costly data construction or fine-tuning and may generalize poorly to unseen domains. 
Divide-then-fuse methods decompose panoramas into less-distorted views, estimate depth with off-the-shelf models, and reconstruct ERP depth through blending~\cite{rey2022360monodepth,peng2023high}, scale alignment~\cite{rey2022360monodepth}, graph optimization~\cite{jung2025rpg360} or temporal consistency \cite{cao2025st}. However, they rely on output-level post-processing, leaving view-dependent biases and global geometric inconsistency unresolved.
In contrast, we introduce a test-time training paradigm that adapts foundation models to panoramic geometry during inference while preserving their perspective-domain depth priors.

\noindent\textbf{Test-Time Training.}
Test-time training (TTT) improves generalization under distribution shifts by adapting models on unlabeled test data. Early methods~\cite{sun2020test,gandelsman2022test} rely on auxiliary self-supervised tasks learned during training, while later approaches use entropy minimization, normalization updates, teacher-student consistency, or continual adaptation~\cite{wang2020tent,wang2022continual,niu2022efficient,niu2023towards}. TTT has also been applied to depth estimation and completion using photometric, temporal, structural, geometric, or modality-specific supervision~\cite{mccraith2020monocular,zhao2024metric,marsal2025simple,park2024test,feng2022360,kim2023calibrating}. However, prior work mainly targets appearance, sensor, or scene shifts, leaving the mismatch between perspective depth priors and panoramic geometry largely unexplored. We address this gap by adapting perspective depth foundation models at test time using cross-view geometric consistency derived from the input panorama.

\begin{figure*}
	\centering
	\includegraphics[width=0.98\textwidth]{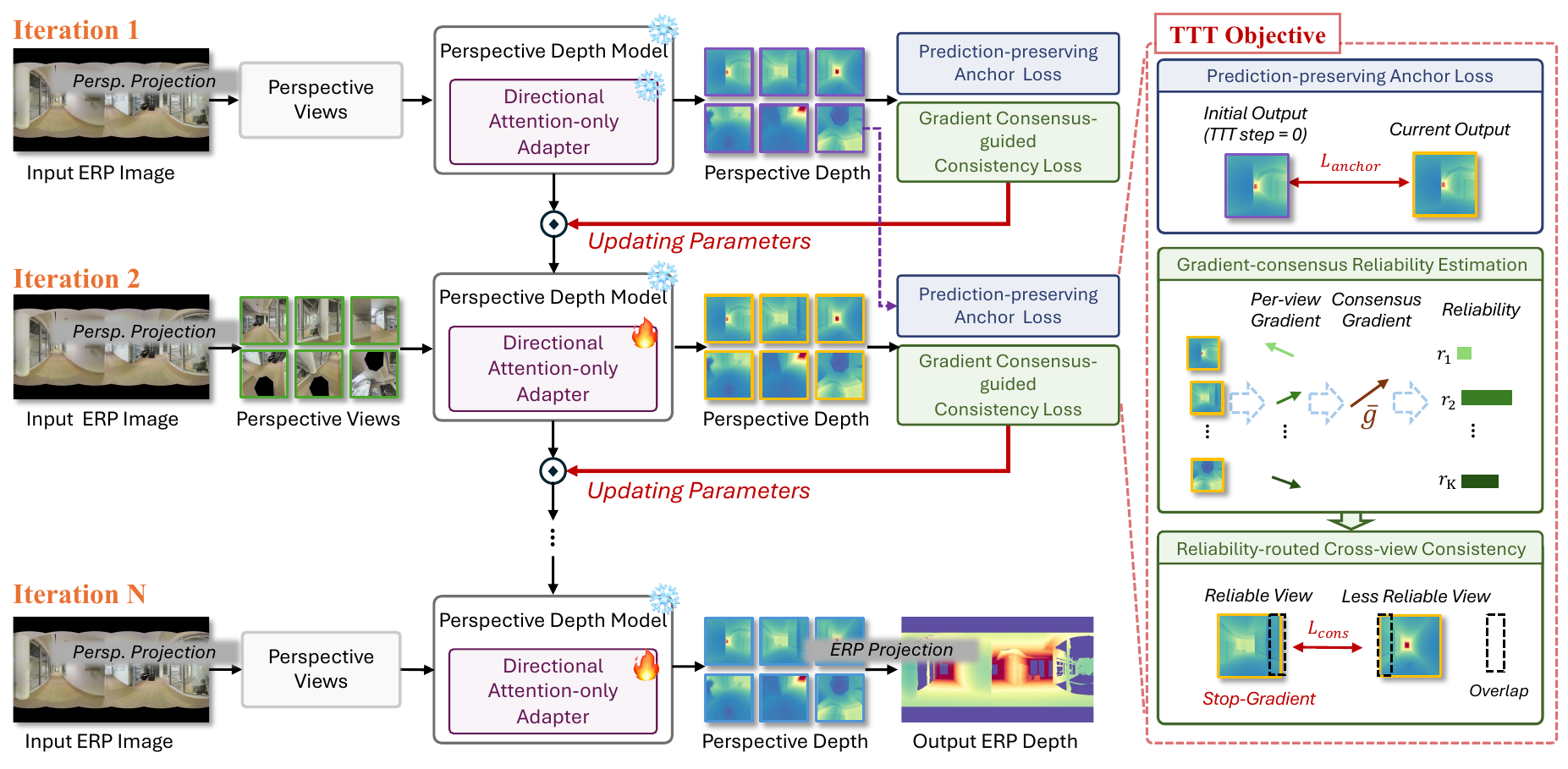}
	\caption{Framework Overview of TTT-360. Given an ERP panorama, TTT-360 projects it into overlapping perspective views and predicts per-view depths using a pretrained perspective depth model. At test time, only lightweight directional attention adapters are updated under a gradient consensus-guided consistency loss and a prediction-preserving anchor loss. The refined per-view depths are finally reprojected and fused into a geometrically consistent ERP depth map.   
 } \label{fig:pipeline}
\end{figure*} 

\section{Methods}
We propose \textbf{TTT-360}, a test-time training framework for adapting perspective depth foundation models to panoramic depth estimation. As illustrated in Fig.~\ref{fig:pipeline}, our \textit{cross-view consistency-driven TTT} reformulates divide-then-fuse inference as a test-time adaptation problem, deriving self-supervised geometric constraints from overlapping perspective views. For reliable supervision, our \textit{gradient consensus-guided cross-view consistency objective} estimates relative view reliability and routes asymmetric supervision from stable anchors. For efficient, prior-preserving adaptation, our \textit{directional attention-only adaptation} freezes the backbone and updates only lightweight norm-preserving adapters.

\subsection{Cross-view Consistency-Driven Test-time Training 
}
\label{3.1} 
To adapt perspective depth foundation models to panoramas, we revisit the divide-then-fuse pipeline from a test-time training (TTT) perspective. 
Given an equirectangular panorama $\mathbf{I}{\in}\mathbb{R}^{H\times W\times 3}$, divide-then-fuse first reprojects it into a set of overlapping perspective views $\{\mathbf{V}_i\}_{i=1}^{K}$, predicts their depths with a pretrained perspective model $f_{\boldsymbol{\theta}}$, and fuses the predictions back to the panoramic domain. 
This formulation allows $f_{\boldsymbol{\theta}}$ to operate under its native perspective geometry. 
However, because standard inference keeps the model frozen, the cross-view inconsistencies arising in overlapping regions can only be addressed through post-hoc alignment or blending~\cite{rey2022360monodepth, jung2025rpg360}.

Our key insight is that these overlap-region inconsistencies can serve as \textit{test-time supervision} for model adaptation, rather than being treated merely as fusion artifacts. 
Since all perspective views are generated from the same panorama, their depth predictions should correspond to a consistent underlying 3D scene after spherical reprojection. 
We therefore treat the pretrained model parameters $\boldsymbol{\theta}$ as adaptable test-time variables and update them by minimizing a cross-view consistency loss over overlapping view pairs:
\begin{equation}
    \boldsymbol{\theta}
    \leftarrow
    \boldsymbol{\theta}
    -
    \lambda
    \nabla_{\boldsymbol{\theta}}
    \sum_{(i,j)\in\mathcal{E}}
    \mathcal{L}_{ij}^{\mathrm{cv}}
    ,
    \label{eq:multi_view_ttt_update}
\end{equation}
where $\mathcal{E}$ denotes overlapping view pairs, $\mathcal{L}_{ij}^{\mathrm{cv}}$ measures spherical cross-view depth discrepancy within their overlap regions, and $\lambda$ is the test-time learning rate. 
This converts divide-then-fuse from a fixed feed-forward inference pipeline into a \textit{cross-view consistency-driven TTT problem},  where overlap discrepancies provide self-supervision for correcting panoramic misalignment.

Based on this high-level formulation, the remaining challenge is twofold: 
\textit{\textbf{(i)}} how to construct a reliable cross-view objective $\mathcal{L}_{ij}^{\mathrm{cv}}$ from imperfect overlapping predictions, where the more trustworthy view is not known a priori, and \textit{\textbf{(ii)}} how to perform efficient and effective test-time adaptation, allowing the supervision signal to correct panoramic misalignment without degrading the pretrained depth prior.
We address the first by designing a gradient consensus-guided reliability routing loss, which selects stable stop-gradient anchors for asymmetric supervision. 
We address the second by inserting lightweight directional adapters into attention layers, enabling parameter-efficient adaptation of geometry-sensitive refinement while keeping the backbone frozen.

\subsection{Gradient Consensus-guided Consistency Objective}
\label{3.2} 
The key to TTT-360 is to turn the overlap between perspective views into a test-time geometric supervision signal. 
For an overlapping view pair $(i,j)\in\mathcal{E}$, let $D_i=f_{\boldsymbol{\theta}}(\mathbf{V}_i)$ and $D_j=f_{\boldsymbol{\theta}}(\mathbf{V}_j)$ be their predicted depth maps. 
Since both views are reprojected from the same panorama, their predictions should explain the same 3D geometry in the overlap region $\Omega_{ij}$. 
Using the known spherical projection, we define the basic cross-view consistency loss as
\begin{equation}
\small
\begin{aligned}
\mathcal{L}_{ij}^{\mathrm{cv}}
= \frac{1}{|\Omega_{ij}|}
\sum_{\mathbf{p}\in\Omega_{ij}}
\left|
\log D_i(\mathbf{p})
-
\log \Pi_{j\rightarrow i}(D_j)(\mathbf{p})
\right|,
\end{aligned}
\label{eq:basic_cv_consistency}
\end{equation}
where $\Pi_{j\rightarrow i}(\cdot)$ maps view $j$'s prediction to view $i$'s coordinate system through spherical reprojection. 

However, symmetric minimization of Eq.~\eqref{eq:basic_cv_consistency} is fragile, because it implicitly assumes equally reliable predictions across overlapping views.
This symmetric assumption often fails for panoramas: views affected by severe distortion, weak texture, or ambiguous geometry may produce biased depth estimates. Under bidirectional optimization, these biased predictions can in turn pull reliable predictions toward erroneous solutions. Therefore, the key challenge in applying cross-view consistency is to identify reliable views as anchors and route supervision toward less reliable views.

\begin{figure}[t]
    \centering
    \includegraphics[width=\linewidth]{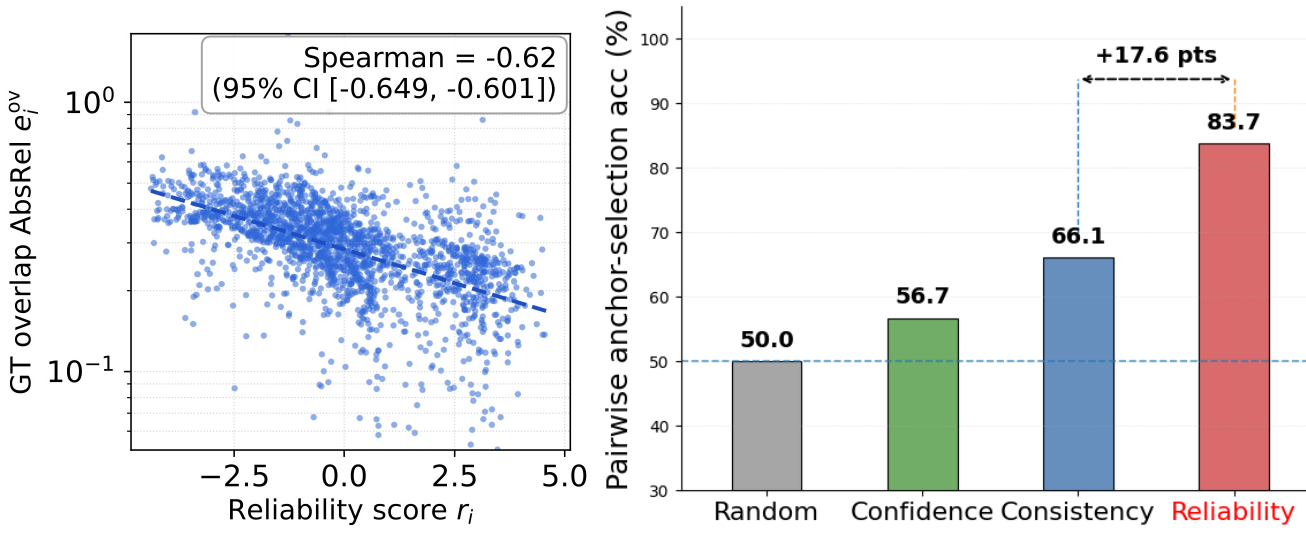}
\caption{
Validation of gradient-consensus reliability.
Left: Standardized reliability scores correlate negatively with ground-truth overlap error.
Right: reliability-based anchor selection achieves the highest pairwise selection accuracy.
}
    \label{grad}
\end{figure}

\noindent\textbf{Gradient-Consensus Reliability.}
To decide which view should serve as a reliable reference, we estimate a view reliability score $r$ using gradient consensus. Specifically, each view-level consistency loss induces a prediction-space gradient that represents its suggested correction direction. Views whose gradients align with the consensus direction are treated as relatively reliable optimization references, as they provide compatible supervision for the global cross-view objective, whereas conflicting gradients may cause destructive interference.
We therefore estimate view reliability by measuring the agreement between each view-induced gradient and the consensus gradient.
Formally, we define the view-level consistency objective as
\begin{equation}
\small
    \mathcal{L}_{i}^{\mathrm{cv}}
    =
    \sum_{j\in\mathcal{N}(i)}
    \mathcal{L}_{ij}^{\mathrm{cv}},
    \label{eq:view_level_cv_loss}
\end{equation}
where $\mathcal{N}(i){=}\{j\mid (i,j)\in\mathcal{E}\}$ denotes the set of views that overlap with view $i$.
Let $\mathbf{D}_{1:K}$ denote the depth predictions of all perspective views. The view-level objective induces a prediction-space correction direction: $\mathbf{g}_i{=}\nabla_{\mathbf{D}_{1:K}}\mathcal{L}_{i}^{\mathrm{cv}}$.
Since all $\mathbf{g}_i$ are defined over the shared prediction space $\mathbf{D}_{1:K}$, their directions are directly comparable. We normalize these gradients and aggregate them into a consensus direction $\bar{\mathbf{g}}$:
\begin{equation}
\small
\hat{\mathbf{g}}_i
=
\frac{\mathbf{g}_i}{\|\mathbf{g}_i\|_2+\epsilon},
\quad
\bar{\mathbf{g}}
=
\frac{\sum_{k=1}^{K}\hat{\mathbf{g}}_k}
{\left\|\sum_{k=1}^{K}\hat{\mathbf{g}}_k\right\|_2+\epsilon},
\label{eq:gradient_consensus}
\end{equation}
where $\epsilon>0$ ensures numerical stability. Consequently, we score view reliability by measuring the cosine similarity between its normalized gradient and the consensus direction: 
\begin{equation}
    r_i
    =
    \left\langle
    \hat{\mathbf{g}}_i,
    \bar{\mathbf{g}}
    \right\rangle,
    \quad i=1,\ldots,K.
    \label{eq:view_reliability}
\end{equation}
A larger $r_i$ indicates that view $i$ induces a correction direction more compatible with the dominant cross-view objective, making it a more suitable anchor candidate.
As shown in Fig.~\ref{grad} (left), the proposed reliability score is negatively correlated with ground-truth overlap error, supporting its use as a proxy for view reliability.

\noindent\textbf{Reliability-routed Asymmetric Consistency Objective.}
Given the reliability scores, we convert the symmetric consistency loss into a directional objective. 
For each pair $(i,j)$, we compare their reliability gap $\Delta r_{ij}=r_i-r_j$. 
If view $i$ is more reliable than view $j$ by a margin $m$, we stop the gradient through $D_i$ and use it as a reference anchor to supervise $D_j$. Conversely, if view $j$ is more reliable, the supervision direction is reversed. When the reliability gap is within the margin, we retain the symmetric consistency objective:
\begin{equation}
\small
\begin{aligned}
\mathcal{L}_{ij}^{\mathrm{acv}}
=
&\mathbf{1}[\Delta r_{ij}>m]\,
\mathcal{L}^{\mathrm{cv}}(\operatorname{sg}(D_i), D_j)
\\
&+
\mathbf{1}[\Delta r_{ij}<-m]\,
\mathcal{L}^{\mathrm{cv}}\left(D_i,\operatorname{sg}(D_j)\right)
\\
&+
\mathbf{1}[|\Delta r_{ij}|\le m]\,
\mathcal{L}^{cv}(D_i, D_j),
\end{aligned}
\label{eq:routed_cv_consistency}
\end{equation}
where $m>0$ denotes a reliability margin, $\operatorname{sg}(\cdot)$ denotes the stop-gradient operator, and $\mathbf{1}[\cdot]$ denotes an indicator function. 
This routing changes the role of consistency from indiscriminate bidirectional matching to reliability-aware geometric propagation.  The test-time update is then formulated as
\begin{equation}
    \boldsymbol{\theta}
    \leftarrow
    \boldsymbol{\theta}
    -
    \lambda
    \nabla_{\boldsymbol{\theta}}
    \sum_{(i,j)\in\mathcal{E}}
    \mathcal{L}_{ij}^{\mathrm{acv}}
    .
    \label{eq:ttt_update}
\end{equation}

We further report pairwise anchor-selection accuracy in Fig.~\ref{grad} (right), defined as the fraction of overlapping pairs for which the selected anchor has lower ground-truth overlap error. Our reliability-based routing outperforms random, confidence-based, and consistency-based alternatives.

\begin{figure*}
	\centering
	\includegraphics[width=1\textwidth]{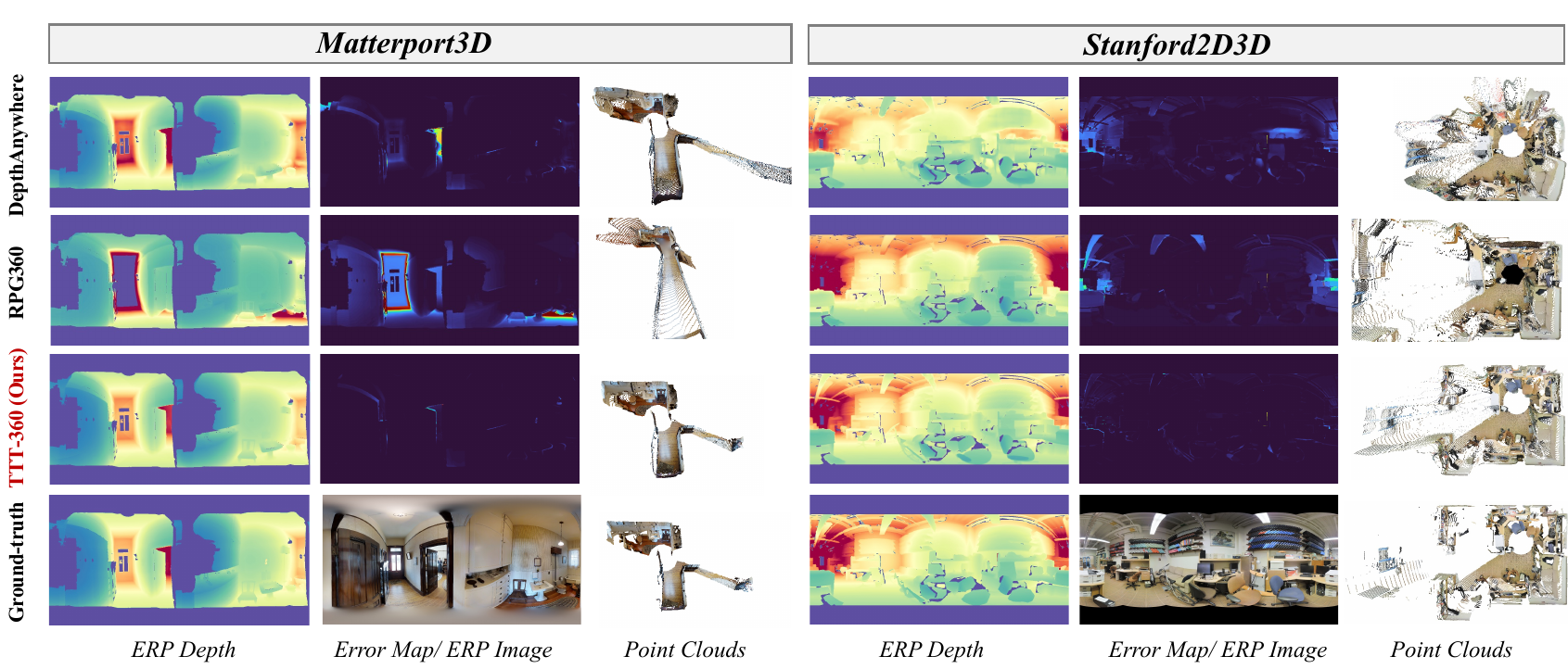}
	\caption{Qualitative comparisons with the SOTA data-driven method DepthAnywhere~\cite{wang2024depth} and divide-then-fuse method RPG360~\cite{jung2025rpg360}.
 } \label{fig:exp1}
\end{figure*} 

\subsection{Directional Attention-Only Adaptation}
\label{3.3} 
Given the cross-view consistency-based TTT objective, the next question is which model parameters to adapt. In principle, this objective can be applied to different parameter subsets, including the encoder, decoder, attention modules, or the entire model. However, broad unconstrained updates are computationally expensive and may overwrite pretrained monocular priors. The adaptation required by TTT-360 is more targeted: the dominant error arises from the mismatch between perspective-trained geometric priors and panoramic view geometry, which manifests as cross-view misalignment after divide-then-fuse inference. Thus, test-time updates should \textit{refine how the model organizes geometric context}, rather than relearn its depth prediction capability.

\noindent\textbf{Attention-Only Adaptation.} 
Motivated by this observation, we examine different modules of the pretrained models and identify attention modules as the primary operators for contextual feature aggregation. Attention plays a central role in contextual feature aggregation~
\cite{yuan2023recurrent, yuan2023structure, yuan2026depth}, enabling cross-view information exchange in multi-view
models~\cite{wang2025vggt, jiang2026fuser} and long-range spatial
reasoning in single-view models~\cite{piccinelli2025unidepthv2}. Both functions are closely related to how geometric context is organized before depth prediction. 
These observations, further supported by Table~\ref{tab:ab3},
motivate us to insert lightweight adapters into attention
projections while freezing the pretrained backbone.

\noindent\textbf{Directional Adaptation.}
Although attention layers provide an effective adaptation space, unconstrained updates to attention projections may disturb the calibrated response scale of the pretrained depth model, causing scale drift during unsupervised test-time adaptation. We therefore define a prior-preserving adaptation space that preserves the pretrained projection magnitude while restricting optimization to directional refinement. This enables geometry-sensitive context refinement while maintaining the scale and stability of the monocular depth prior. 

We instantiate this constraint using a low-rank magnitude-direction decomposition following~\citet{liu2024dora}.
Let $\mathbf{W}_0\in\mathbb{R}^{d_{\mathrm{out}}\times d_{\mathrm{in}}}$ be a frozen pretrained projection matrix in an attention layer. 
We parameterize its test-time update as
\begin{equation}
    \tilde{\mathbf{W}}
    =
    \mathcal{N}_{\mathrm{row}}
    \left(
    \mathbf{W}_0
    +
    \frac{\alpha}{r}
    \mathbf{B}\mathbf{A};
    \mathbf{W}_0
    \right),
    \label{eq:directional_adapter}
\end{equation}
where $\mathbf{A}\in\mathbb{R}^{r\times d_{\mathrm{in}}}$ and $\mathbf{B}\in\mathbb{R}^{d_{\mathrm{out}}\times r}$ are trainable low-rank factors, $r$ is the rank, and $\alpha$ controls the update scale. 
The operator $\mathcal{N}_{\mathrm{row}}(\mathbf{W};\mathbf{W}_0)$ normalizes each row of $\mathbf{W}$ to preserve the row-wise $\ell_2$ norm of $\mathbf{W}_0$. 
Thus, the adapter changes the orientation of the projection weights %directional subspace of the projection
while keeping its pretrained response magnitude. 

We apply this directional adaptation to the query-key-value (QKV) projections and the output projection of attention layers. 
The QKV adapters refine attention correspondence and feature retrieval, while the output adapter re-aligns the aggregated geometric context back to the representation space. 
With all pretrained weights frozen, TTT-360 updates only the adapter parameters
\begin{equation}
    \tilde{\boldsymbol{\theta}}
    =
    \{
    \mathbf{A}_{\ell},
    \mathbf{B}_{\ell}
    \}_{\ell=1}^{L},
\end{equation}
where $L$ denotes the number of adapted attention layers. 

\begin{table*}[t]
\centering
\small
\renewcommand{\arraystretch}{1.15}
\begin{tabular}{lccccccccc}
\toprule
&\multicolumn{3}{c}{\textbf{Matterport3D}}
& \multicolumn{3}{c}{\textbf{Stanford2D3D}} 
& \multicolumn{3}{c}{\textbf{Replica360-2K}} \\
\cmidrule(lr){2-4} \cmidrule(lr){5-7}  \cmidrule(lr){8-10}
\textbf{Method} 
& AbsRel$\downarrow$ & $\delta_1\uparrow$ & $\delta_2\uparrow$
& AbsRel$\downarrow$ & $\delta_1\uparrow$ & $\delta_2\uparrow$ 
& AbsRel$\downarrow$ & $\delta_1\uparrow$ & $\delta_2\uparrow$ \\
\midrule
DepthAnything3 (DA3)~\cite{lin2025depth}                 & 0.250 & 0.632 & 0.869 & 0.251 & 0.597 & 0.847  & 0.191 & 0.702 &  0.927 \\
VGGT~\cite{wang2025vggt}           & 0.278 & 0.556 & 0.817 & 0.379 & 0.461 & 0.711 & 0.179 & 0.707 & 0.935 \\
UniDepthv2~\cite{piccinelli2025unidepthv2}           & 0.221 & 0.645 & 0.909 & 0.199 & 0.714 & 0.944 & 0.203 & 0.663 & 0.932 \\
\midrule
BiFuse$^\ast$~\cite{wang2020bifuse}                 & 0.205 & 0.845 & 0.932 & 0.120 & 0.862 & -    & 0.318 & 0.591 & 0.840 \\
UniFuse$^\ast$~\cite{jiang2021unifuse}                 & 0.106 & 0.890 & 0.962 &  0.094 & 0.913 & - & 0.233 & 0.728 & 0.905 \\
DepthAnywhere$^\ast$~\cite{wang2024depth}           & 0.089 & 0.911 & 0.975 & 0.082 & 0.927 & 0.978 & 0.219 & 0.763 & 0.905 \\
DepthAnyCamera~\cite{guo2025depth}    & 0.156 & 0.773 & 0.956 &  0.124 & 0.859 & 0.976 & 0.142 & 0.803 & 0.960 \\
PanDA~\cite{cao2025panda}                   & 0.088 & 0.921 & \underline{0.983} & 0.165 & 0.732 & 0.854  & 0.310 & 0.442 & 0.773 \\
DA$^{2}$~\cite{li20252}                & 0.103 & 0.895 & --   & 0.069 & 0.956 & --     & 0.084 & 0.923 & 0.988 \\
360MD~\cite{rey2022360monodepth}                   & 0.264 & 0.612 & 0.854 &  0.268 & 0.636 & 0.878 & 0.167 & 0.769 & 0.948 \\
360MD (DA3)~\cite{rey2022360monodepth}             & 0.164 & 0.780 & 0.945 &  0.254 & 0.582 & 0.853 &  0.232 & 0.703 & 0.912 \\
DA360~\cite{jiang2025depth}             & \underline{0.079} & \underline{0.940} & - &  0.071 & 0.935 & - &  - & - & - \\
RPG360~\cite{jung2025rpg360}                  & 0.203 & 0.859 & 0.953 & 0.099 & 0.913 & 0.974  & \underline{0.049} & 0.967 & 0.992 \\
RPG360 (DA3)~\cite{jung2025rpg360}             & 0.112 & 0.895 & 0.972 & 0.067 & 0.956 & 0.984 & 0.063 & 0.948 & 0.990 \\
VGGT-360~\cite{yuan2026vggt}                & 0.083 & 0.935 & 0.978 & 0.068 & 0.953 & 0.983 & 0.075 & 0.934 & 0.985 \\
\midrule
\rowcolor{groupgray}
\textbf{Ours (DA3)}           & 0.089 & 0.925 & 0.977 & \textbf{0.059} & \textbf{0.960} & \textbf{0.987} & \textbf{0.047} & \underline{0.972} & \underline{0.993} \\
\rowcolor{groupgray}
\textbf{Ours (VGGT)}           & \textbf{0.077} & \textbf{0.945} & \textbf{0.987} & \underline{0.065} & \underline{0.959} & \underline{0.986} & \underline{0.049} & \textbf{0.974} &  \textbf{0.998} \\
\rowcolor{groupgray}
\textbf{Ours (UniDepthv2)}    & 0.117 & 0.889 & 0.977 & 0.090 & 0.944 & 0.984 & 0.093 & 0.919 & 0.984 \\
\bottomrule
\end{tabular}
\caption{
Quantitative comparison on Matterport3D, Stanford2D3D, and Replica360-2K. $^\ast$ indicates training on Matterport3D; otherwise, results are zero-shot. (DA3) denotes variants using DepthAnything3 as the backbone.}
\label{table11}
\end{table*}

\begin{table}[t]
\centering
\begin{tabular}{lcc}
\toprule
Method & AbsRel $\downarrow$ & RMSE $\downarrow$ \\
\midrule
\rowcolor{groupgray}
\multicolumn{3}{c}{\textit{Overall Components}} \\
DA3 & 0.2513 & 0.6959 \\
DA3 (divide-then-fuse) & 0.0702 & 0.3023 \\
DA3 + Cons. Loss & 0.0607 & 0.2873 \\
DA3 + Cons. Loss + Anchor & \textbf{0.0593} & \textbf{0.2855} \\
\midrule
\rowcolor{groupgray}
\multicolumn{3}{c}{\textit{Consistency Loss Design}} \\
Symmetric Cons. & 0.0609 & 0.2909 \\
Reliability + Symmetric Cons. & 0.0603 & 0.2901 \\
Reliability + Asymmetric Cons. & \textbf{0.0593} & \textbf{0.2855} \\
\bottomrule
\end{tabular}
\caption{Ablation study of test-time objective.}
\label{ab1}
\end{table}

\noindent\textbf{Prediction-preserving Anchor Regularization.}
Beyond the prior-preserving directional adapters,
we further introduce an explicit \textit{anchor regularization} that keeps the adapted predictions close to the frozen model’s initial outputs.
Let $D_i^{\boldsymbol{\theta}_0}$ denote the initial depth prediction before TTT. 
The anchor loss is defined in log-depth space as
\begin{equation}
    \mathcal{L}_{\mathrm{anchor}}
    =
    \frac{1}{K}
    \sum_{i=1}^{K}
    \left\|
    \log D_i^{\boldsymbol{\theta}}
    -
    \log D_i^{\boldsymbol{\theta}_0}
    \right\|_1 .
    \label{eq:anchor_loss}
\end{equation}
The log-depth formulation constrains relative depth changes while reducing scale sensitivity. Combining the reliability-routed consistency loss with this anchor loss, the final test-time update is formulated as
\begin{equation}
    \tilde{\boldsymbol{\theta}}
    \leftarrow
    \tilde{\boldsymbol{\theta}}
    -
    \lambda
    \nabla_{\tilde{\boldsymbol{\theta}}}
    \Big(
    \sum_{(i,j)\in\mathcal{E}}
    \mathcal{L}_{ij}^{\mathrm{acv}}
    +
    \beta_a
    \mathcal{L}_{\mathrm{anchor}}
    \Big),
    \label{eq:final_ttt_update}
\end{equation}
where $\beta_a$ controls the strength of the anchor regularization.

\begin{figure}[t]
\centering
\noindent\includegraphics[width=0.97\linewidth]{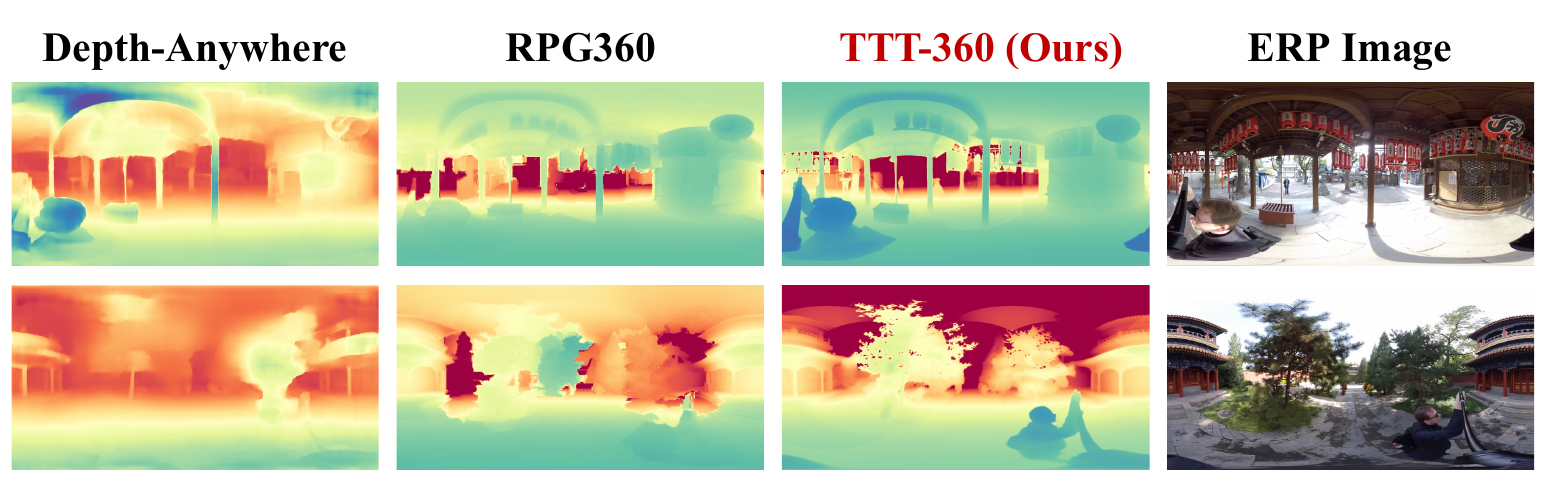}
\caption{Qualitative comparison on outdoor OmniPhotos.}
\label{fig2}
\end{figure}

\section{Experiments}

\subsection{Experimental Settings}
\noindent\textbf{Datasets.}
We evaluate TTT-360 on Matterport3D~\cite{chang2017matterport3d}, Stanford2D3D~\cite{armeni2017joint}, and Replica360-2K~\cite{straub2019replica, rey2022360monodepth}. We further assess outdoor generalization qualitatively on OmniPhotos~\cite{bertel2020omniphotos}, following~\citet{yuan2026vggt}, as ground-truth depth is unavailable.

\noindent\textbf{Implementation Details.}
We evaluate TTT-360 on three representative backbones: DepthAnything3~\cite{lin2025depth} for multi-view depth estimation, UniDepthv2~\cite{piccinelli2025unidepthv2} for single-image depth estimation, and VGGT~\cite{wang2025vggt} for 3D modeling. Each panorama is projected into $K=8$ views. TTT runs for 15 iterations with $\lambda=10^{-3}$, $m=0.25$, and $\beta_a=0.01$. The adapters use $r=8$ and $\alpha=8$. Experiments are conducted on NVIDIA L20 GPUs.

\begin{figure}[t]
\centering
\includegraphics[width=\linewidth]{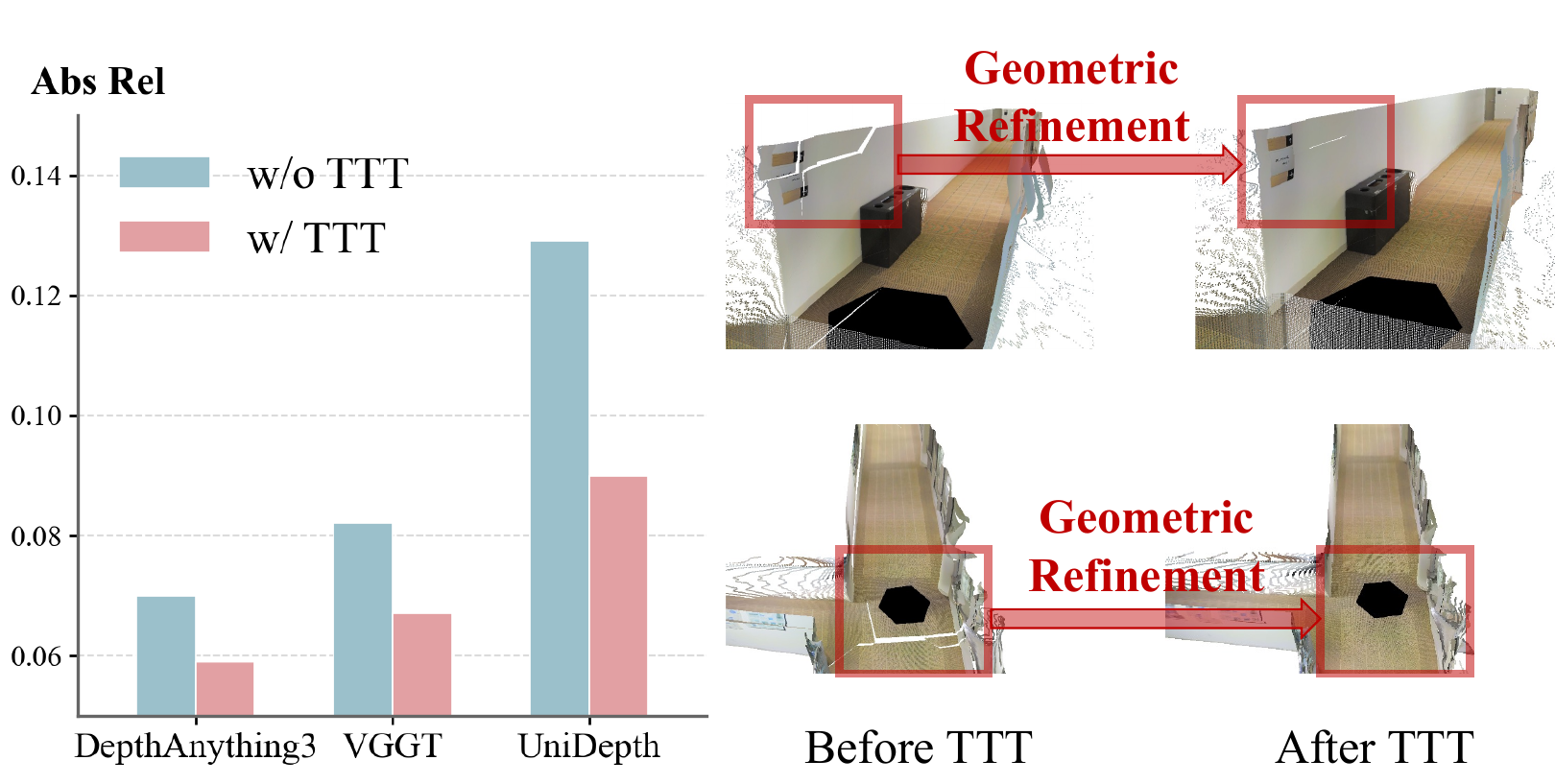}
\caption{Effect of Test-Time Training.}
\label{fig:abtime}
\end{figure}

\begin{table}[t]
\centering
\small
\setlength{\tabcolsep}{1mm}
\begin{tabular}{lcccc}
\toprule
\multirow{2}{*}{\textbf{Adaptation Space}} 
& \multicolumn{2}{c}{\textbf{DepthAnything3}}
& \multicolumn{2}{c}{\textbf{UniDepthv2}} \\
\cmidrule(lr){2-3} \cmidrule(lr){4-5}
& \textbf{Params.} & \textbf{AbsRel $\downarrow$}
& \textbf{Params.} & \textbf{AbsRel $\downarrow$} \\
\midrule
\rowcolor{groupgray}
\multicolumn{5}{c}{\textit{Full Parameter Updates}} \\
Full Model           &1335.7M& 0.0632   &  353.8M & 0.2652  \\
Decoder            & 50.1M   & 0.0701 & 49.5M & 0.1441 \\
Encoder            & 1155.3M & 0.0620 & 304.4M & 0.1672 \\
LayerNorm          & 0.3M    & 0.0686 & 0.1M & 0.1274 \\
Attention              & 377.7M  & 0.0621 & 119.7M & 0.1293 \\
\midrule
\rowcolor{groupgray}
\multicolumn{5}{c}{\textit{Additive Parameter Updates}} \\
Attn. adapters       & 1.1M & 0.0603 & 0.5M & 0.1026 \\
\rowcolor{oursblue}
\textbf{Directional adapters}
& 1.1M & \textbf{0.0593}
& 0.5M & \textbf{0.0903} \\
\bottomrule
\end{tabular}
\caption{Ablation study on adaptation space.}
\label{tab:ab3}
\end{table}

\subsection{Comparison with State-of-the-Art Methods}
\noindent\textbf{Quantitative Comparison.}
We evaluate TTT-360 on Matterport3D~\cite{chang2017matterport3d}, Stanford2D3D~\cite{armeni2017joint}, and Replica360-2K~\cite{straub2019replica, rey2022360monodepth}. 
As shown in Table~\ref{table11}, TTT-360 consistently outperforms panorama-specific models (BiFuse~\cite{wang2020bifuse} and UniFuse~\cite{jiang2021unifuse}) and foundation model-based methods (DepthAnywhere~\cite{wang2024depth} and RPG360~\cite{jung2025rpg360}) without panoramic-domain training. The consistent gains demonstrate strong cross-domain generalization and the effectiveness of cross-view consistency as source-free supervision.

\noindent\textbf{Qualitative Comparison on Indoor and Outdoor Scenes.}
We provide qualitative comparisons on indoor Matterport3D~\cite{chang2017matterport3d} and Stanford2D3D~\cite{armeni2017joint}, as well as outdoor OmniPhotos~\cite{bertel2020omniphotos}, to assess geometric consistency and structural accuracy. As shown in Figure~\ref{fig:exp1}, DepthAnywhere~\cite{wang2024depth} exhibits structural distortions on unseen indoor domains, while RPG360~\cite{jung2025rpg360} produces less stable predictions due to post-hoc fusion without explicit cross-view geometric constraints. In contrast, TTT-360 yields sharper boundaries and more coherent global geometry by enforcing cross-view consistency at test time. Similar trends are observed on outdoor OmniPhotos in Figure~\ref{fig2}. TTT-360 better preserves both global structure and local geometry by adapting pretrained monocular priors with test-time cross-view supervision.

\subsection{Ablation Studies and Analysis}

\noindent\textbf{Effect of Test-Time Training.}
We first evaluate the overall effect of test-time training. Figure~\ref{fig:abtime} shows that TTT-360 consistently reduces AbsRel across DepthAnything3~\cite{lin2025depth}, UniDepthv2~\cite{piccinelli2025unidepthv2}, and VGGT~\cite{wang2025vggt}, demonstrating the model-agnostic effectiveness of cross-view consistency for panoramic adaptation. The qualitative comparison further shows that TTT-360 reduces cross-view misalignment and structural discontinuities, yielding more coherent geometry.
\begin{figure}[t]
\centering
\includegraphics[width=0.98\linewidth]{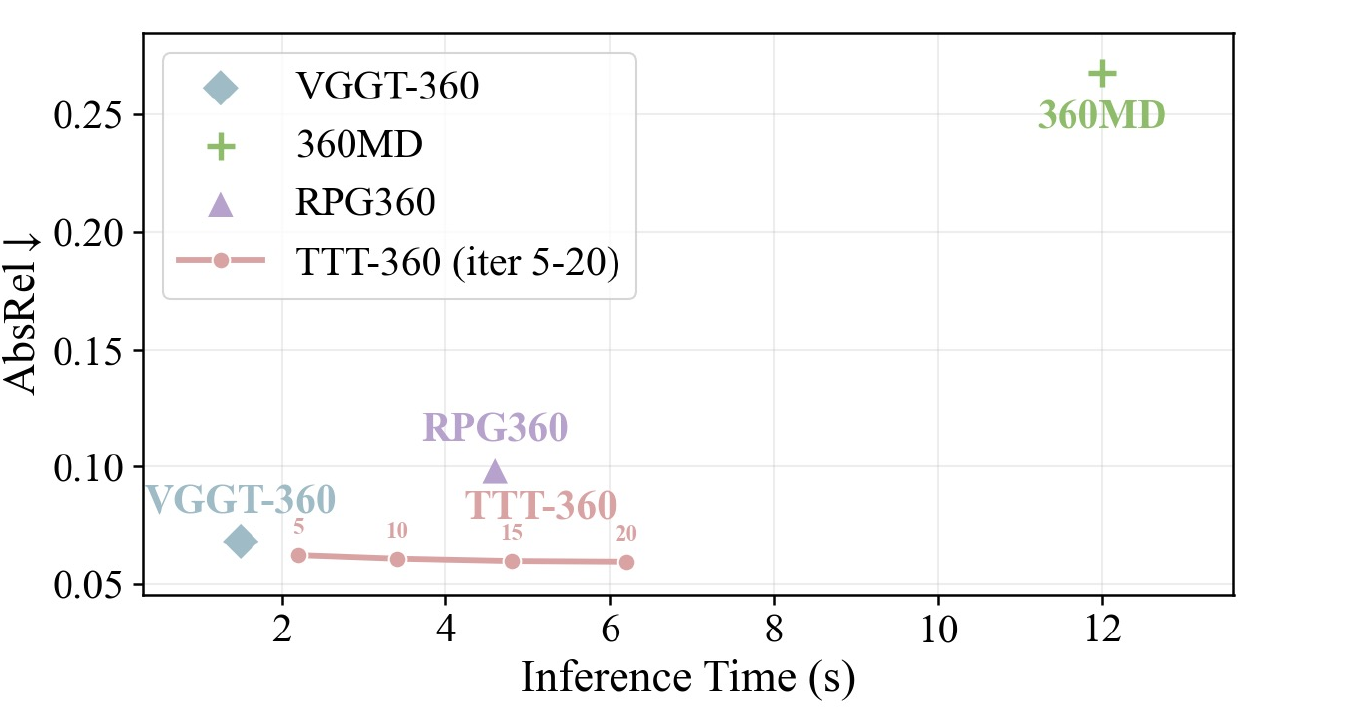}
\caption{Accuracy-efficiency trade-off.}
\label{fig:ab4}
\end{figure} 

\noindent\textbf{Impact of Test-Time Objective Design.}
Table~\ref{ab1} analyzes the test-time objective design. Divide-then-fuse improves over direct DepthAnything3 inference, and cross-view consistency further enhances geometric agreement. The anchor loss provides additional gains by preserving pretrained monocular priors. Among consistency designs, reliability-routed asymmetric supervision performs best, outperforming both symmetric consistency and simple reliability weighting.

\noindent\textbf{Ablation on the Adaptation Space.}
Table~\ref{tab:ab3} %~\ref{fig:ab4} 
analyzes the adaptation space for test-time optimization. 
Full-parameter updates on the decoder, encoder, or attention layers are parameter-intensive and suboptimal on either DepthAnything3~\cite{lin2025depth} or UniDepthv2~\cite{piccinelli2025unidepthv2}, suggesting that naively updating pretrained modules is inefficient and may disturb the original depth priors. 
In contrast, lightweight attention adapters achieve better performance with far fewer parameters, while our directional adapters obtain the best AbsRel on both backbones, confirming their effectiveness and parameter efficiency.

\noindent\textbf{Efficiency and TTT-Step Analysis.}
Figure~\ref{fig:ab4} compares the accuracy-efficiency trade-off of TTT-360 with representative divide-then-fuse methods and TTT iteration budgets. 
TTT-360 outperforms 360MD~\cite{rey2022360monodepth} in both accuracy and runtime, and achieves higher accuracy than RPG360~\cite{jung2025rpg360} with comparable or lower cost. 
Across different test-time iteration budgets, TTT-360 consistently maintains strong performance, enabling flexible control over accuracy and efficiency.

\subsection{Limitations and Conclusion}

\noindent\textbf{Failure Cases.}
Despite its robust gradient-consensus objective, TTT-360 remains limited in weakly constrained regions, such as sky and distant structures, where cross-view consistency becomes unreliable.
\begin{figure}[h]
    \centering
    \includegraphics[width=0.95\linewidth]{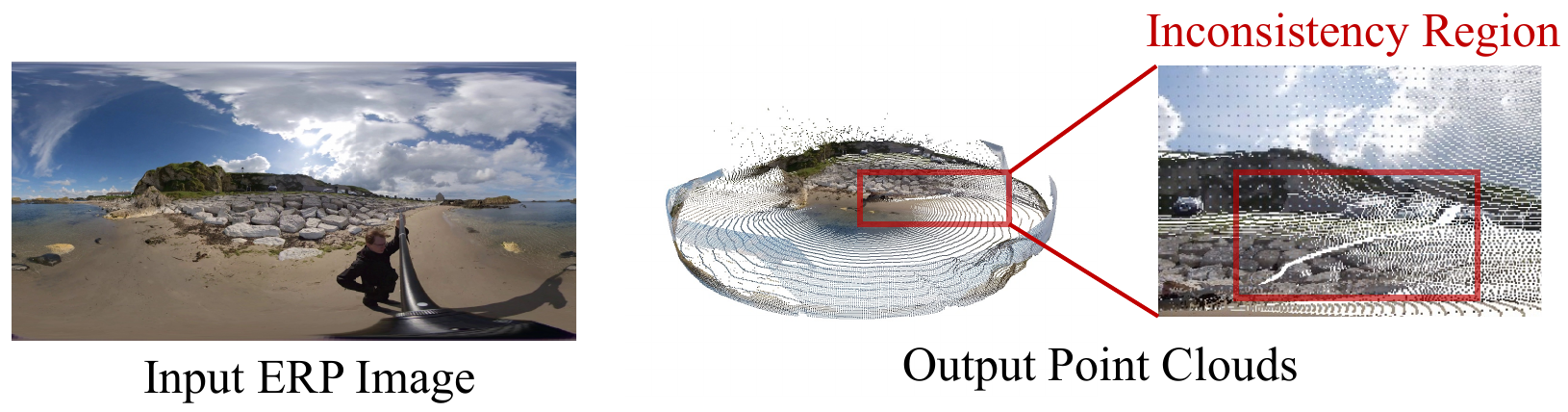}
    \caption{Failure cases of TTT-360.}
    \label{fig:failure_cases}
\end{figure}
As shown in Figure~\ref{fig:failure_cases}, predictions in these regions rely mainly on pretrained monocular priors. Future work may incorporate semantic-aware masking and uncertainty estimation to enhance adaptation in scenarios with highly unreliable geometric constraints.

\noindent\textbf{Conclusion.}
We proposed TTT-360, a zero-shot framework that adapts perspective depth foundation models to panoramic depth estimation at test time. It converts overlap-induced inconsistencies into self-supervised spherical constraints, enabling consistency-driven adaptation without panoramic supervision. Gradient-consensus reliability routing provides robust asymmetric supervision, while lightweight directional attention adapters preserve pretrained depth priors. Experiments across multiple benchmarks and backbones demonstrate consistent gains in accuracy, geometric consistency, and generalization.

\section{Acknowledgments}
This research is supported by the National Research Foundation, Singapore under its AI Singapore Programme (AISG Award No: AISG3-RP-2024-033).

\bibliography{aaai2027}

\end{document}